\documentclass[10pt,letterpaper,journal]{IEEEtran}

\ifdefined\pdfminorversion
\fi

\usepackage{cite}
\usepackage{amsmath,amssymb}
\usepackage{graphicx}
\usepackage{booktabs}
\usepackage{float}
\usepackage{url}
\usepackage{array}
\usepackage{xspace}
\usepackage{placeins}

\usepackage[hidelinks]{hyperref}

\newcommand{\runinhead}[1]{\textbf{#1}}
\newcommand{\emailaddr}[1]{{\urlstyle{same}\nolinkurl{#1}}}

\providecommand{\Description}[1]{}

\newcolumntype{L}[1]{>{\raggedright\arraybackslash}p{#1}}
\newcolumntype{C}[1]{>{\centering\arraybackslash}p{#1}}

\begin{document}
\bstctlcite{IEEEReferenceControl}

\title{FlexTrack: Adaptive Frame Rate Control for Efficient Multi-Object Tracking on Edge Devices}

\author{Xujiang~Tang,
        Yutao~Tang,
        Lingying~Zhao,
        Guangxi~Chen,
        Zhengrui~Qin,\\
        Rui~Qiu,
        Wenhao~Wang,
        and Jie~Ren%
\thanks{Xujiang Tang, Yutao Tang, Lingying Zhao, Guangxi Chen, Rui Qiu, Wenhao Wang, and Jie Ren are with the School of Artificial Intelligence, Guilin University of Electronic Technology, Guilin, Guangxi, China (e-mail of Xujiang Tang: \emailaddr{beiderbecke@mails.guet.edu.cn}). Yutao Tang and Guangxi Chen are also with Guangxi Academy of Artificial Intelligence, Nanning, Guangxi, China.}%
\thanks{Zhengrui Qin is with Northwest Missouri State University, Maryville, MO, USA.}%
\thanks{This work has been submitted to the IEEE for possible publication. Copyright may be transferred without notice, after which this version may no longer be accessible.}%
\thanks{Corresponding author: Yutao Tang (e-mail: \emailaddr{Yutao.Tang@guet.edu.cn}).}%
}

\markboth{Preprint. Submitted to IEEE Transactions on Multimedia}%
{Tang \MakeLowercase{\textit{et al.}}: FlexTrack: Adaptive Frame Rate Control for Efficient Multi-Object Tracking on Edge Devices}

\maketitle

\begin{abstract}
Multi-camera edge multi-object tracking (MOT) incurs growing encoding, transmission, and inference costs as the number of concurrent streams increases. Frame rate determines both input workload and temporal evidence for motion prediction and cross-frame association, coupling resource control with tracking requirements. Our key observation is that the sampling density needed to maintain tracking quality varies across scenes and over time. We present FlexTrack, a closed-loop edge MOT system that treats source-side frame rate as a per-stream online control variable driven by tracking states. FlexTrack integrates a sampling-aware tracker and a window-level Mamba controller that reuses intermediate tracking outputs. Sources use controller feedback to select frames before encoding. On three public MOT benchmarks, FlexTrack reduces detector calls by 17.9--57.1\% across sequences. It saves the least on sequences whose tracking accuracy is most sensitive to reduced frame rates and adjusts the rate over time within a sequence. In a four-stream RTSP/H.264 edge deployment, FlexTrack reduces the average network traffic rate by 24.87\% and the number of processed frames by 35.35\%. Average MOTA remains within 0.1 percentage points of Native when evaluated at each policy's processed timestamps. These results demonstrate that tracking-state feedback can guide source-side sampling to reduce detector calls and network traffic while maintaining tracking accuracy in deployment.

\end{abstract}


\section{Introduction}
\label{sec:introduction}

\begin{figure}[t]
  \centering
  \includegraphics[width=\linewidth]{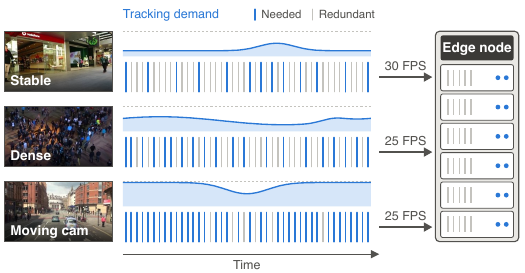}
  \caption{Redundant frames in multi-camera edge MOT. Each stream is encoded, uploaded, detected, and tracked at its native frame rate, whereas the frames needed to maintain tracking quality (blue curves, illustrative) vary across scenes and over time. The remaining frames (gray) still consume encoding, uplink, and detection resources; Section~\ref{sec:motivation} quantifies this gap.}
  \Description{Three camera streams, labeled Stable, Dense, and Moving cam, each show a row of native-rate frame ticks under a curve of tracking demand. Blue ticks mark needed frames and gray ticks mark redundant frames. The stable stream needs few frames, the dense stream a moderate share, and the moving-camera stream nearly all frames, and each curve changes over time. All three streams enter an edge node at their native rates of 30, 25, and 25 FPS.}
  \label{fig:intro-deployment}
\end{figure}

Edge computing places computational resources near video sources to support multi-camera video analytics~\cite{LAVEA,VideoStorm,EdgeVASurvey}. In such deployments, multi-object tracking (MOT) continuously estimates object trajectories for applications such as security surveillance, crowd counting, and behavior analysis~\cite{SORT,DeepSORT,FairMOT,ByteTrack}. As shown in Fig.~\ref{fig:intro-deployment}, each camera uploads its stream to a nearby edge node for detection and cross-frame association. Each frame thus incurs source encoding, uplink transmission, and edge inference; as the number of concurrent streams increases, these workloads accumulate and compete with other services for shared resources~\cite{LAVEA,VideoStorm,Gecko}. Yet streams are usually uploaded and analyzed at the camera's native frame rate of 25 or 30\,FPS, a setting inherited from capture conventions rather than derived from what tracking needs.

\begin{figure*}[!t]
  \centering
  \includegraphics[width=\textwidth]{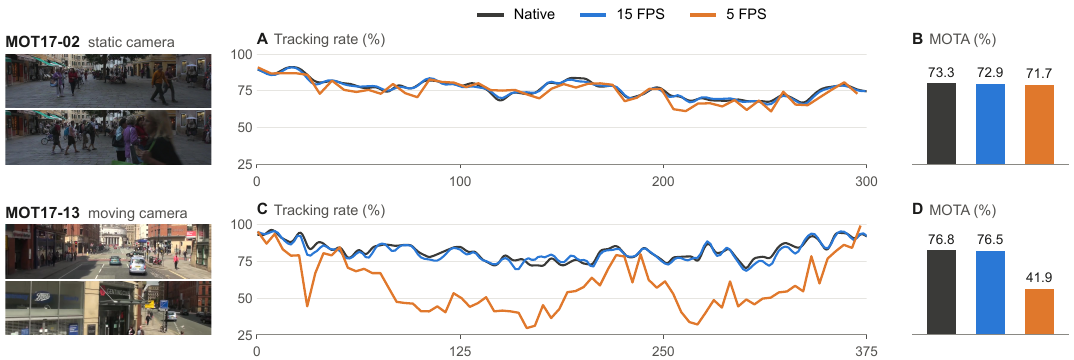}
  \caption{Frame-rate sensitivity of FairMOT (with its own detector) on MOT17-02 (top; static camera, native 30\,FPS) and MOT17-13 (bottom; moving camera, native 25\,FPS). (A, C) Per-frame tracking rate, i.e., the percentage of ground-truth objects matched to tracking outputs, plotted against the native frame index and Gaussian-smoothed ($\sigma=0.09$\,s of video time). (B, D) MOTA at each frame rate. Curves and MOTA use the first half of each sequence; example frames are drawn from the full sequence.}
  \Description{Frame-rate sensitivity for two MOT17 training sequences. For MOT17-02, the per-frame tracking rates under native, 15, and 5 FPS remain similar and MOTA drops only slightly when the rate is reduced. For MOT17-13, the 5 FPS tracking rate diverges and MOTA drops sharply.}
  \label{fig:motivation-sensitivity}
\end{figure*}

Prior work reduces analytics cost in three ways. Model selection, configuration tuning, and resolution adaptation reduce processing cost~\cite{VideoStorm,chameleon,SmartAdapt,DeepScale,FastTuner}, while adaptive streaming and bandwidth allocation reduce transmission cost~\cite{AWStream,DDS,JCAB}. Yet these methods focus on resource and configuration tuning rather than determining the frame rate that MOT needs, and FastTuner explicitly excludes frame rate from its action space~\cite{FastTuner}. Frame filtering and skipping reduce the number of processed frames~\cite{Reducto,NoScope,Glimpse,MARLIN,DetectOrTrack}, but they decide frame by frame from content change or local tracking reliability, mostly for per-frame queries, rather than setting a sampling rate at which a tracker can maintain identities. This matters because MOT is stateful. A dropped frame lengthens the interval across which trajectories must be linked, and its cost surfaces later in association and identity maintenance. SR-Track improves tracking on a given sparse sequence~\cite{SR-Track} but does not decide how many frames the tracker should receive. The open problem for MOT is therefore how many frames to deliver to the tracker, as determined by the tracking requirements themselves.

Source-side frame rate is the control variable for this problem, and it plays two roles. As a resource variable, it determines how many frames are encoded, transmitted, and detected; a frame skipped at the source incurs none of the three costs, and this control composes with resolution or bitrate adaptation. As a tracking variable, it sets the observation interval. Longer intervals force motion prediction to extrapolate further, make association more ambiguous, and misalign lost-track retention counted in frames. Saving resources and preserving tracking quality thus pull one variable in opposite directions.

Our key observation is that the sampling density needed to maintain tracking quality varies both across cameras and over time within a stream (Section~\ref{sec:motivation}). Lowering the frame rate to 5\,FPS reduces MOTA by only 1.5 percentage points in a static-camera scene but by 34.9 points in a vehicle-mounted scene, and within the vehicle-mounted sequence, 15\,FPS costs 0.3 points in the first half but 22.3 points in the second. A uniform high rate thus wastes resources in stable periods, a uniform low rate breaks tracking in dynamic periods, and even a rate calibrated offline per camera cannot serve both. Moreover, this demand is reflected in the tracker's own state rather than in image change. A dense crowd changes the image substantially yet may move smoothly, whereas a few fast targets in a static scene change it little yet may need a higher rate. Intermediate tracking outputs, such as detection confidence, track uncertainty, and association stability, capture these conditions as by-products of edge-side processing, without extra sensing at the cameras.

Turning this observation into a deployable system raises three challenges. First, existing trackers parameterize motion extrapolation, process noise, and lost-track retention for a fixed frame interval, causing mismatches when the frame rate changes online~\cite{SR-Track}. Second, control forms a closed loop. The controller must predict the next period's demand from tracking states produced under its own earlier decisions, and no ground-truth frame-rate label exists. Third, dropping frames at the edge saves detection but not encoding or transmission, so decisions must reach each source before encoding.

We present FlexTrack, a closed-loop edge MOT system that treats source-side frame rate as a per-stream online control variable driven by tracking states. A sampling-aware tracker adapts to the actual observation interval, a window-level Mamba controller selects the frame-rate tier for each 2\,s window from intermediate tracking outputs, and each source applies the selected tier before encoding.

We summarize our main contributions below.
\begin{enumerate}
\item We find that the frame-rate demand of MOT varies across scenes and over time within a stream, and we formulate per-stream online frame-rate control that is driven by tracking states rather than image change and applied at the source (Section~\ref{sec:motivation}).
\item We design a sampling-aware tracker that adapts motion prediction, process noise, and lost-track retention to variable observation intervals (Section~\ref{sec:tracker}).
\item We design a window-level Mamba controller that maps intermediate tracking outputs to next-window frame-rate tiers, and we train it with rollout-generated labels on tracking states produced under multiple rates and with an asymmetric cost that penalizes under-sampling (Sections~\ref{sec:controller} and~\ref{sec:training}).
\item We implement source-side frame selection before encoding and evaluate FlexTrack on three public MOT benchmarks with FairMOT and ByteTrack, against fixed-rate policies and Reducto, and in a four-stream edge deployment, where it reduces processed frames by 35.35\% and average network traffic by 24.87\% with average MOTA within 0.1 percentage points of Native at processed timestamps (Section~\ref{sec:evaluation}).
\end{enumerate}

\section{Motivation}
\label{sec:motivation}

\subsection{Frame-Rate Sensitivity Differs Across Scenes}
\label{sec:motivation-scene}

We selected two MOT17 training sequences. MOT17-02 is a stationary-camera plaza scene with smooth object motion, and MOT17-13 is recorded from a moving vehicle with persistent viewpoint changes. Using FairMOT with its own detector, we tracked the first half of each sequence at the native frame rate, 15\,FPS, and 5\,FPS (Fig.~\ref{fig:motivation-sensitivity}). Because the public FairMOT weights were trained on these sequences, we compare changes across frame rates rather than absolute accuracy.

On MOT17-02, the per-frame tracking-rate curves at the three frame rates largely overlapped, and 5\,FPS retained a MOTA of 71.7, only 1.5 percentage points below the native 73.3. On MOT17-13, the 5\,FPS curve declined markedly, and MOTA fell from 76.8 to 41.9, a decrease of 34.9 points. A uniform frame rate thus spends resources on frames that add little in stable scenes yet breaks cross-frame association in dynamic ones.

\subsection{Frame-Rate Demand Changes Over Time}
\label{sec:motivation-time}

Differences between sequences alone would suggest calibrating one fixed frame rate per camera offline. This is insufficient in dynamic scenes, because the demand of a single stream also changes over time. With the same tracker and detector, 15\,FPS lowered MOTA on MOT17-13 by only 0.3 percentage points in the first half (Fig.~\ref{fig:motivation-sensitivity}; 76.8 to 76.5) but by 22.3 points in the second half (Table~\ref{tab:mot17}; 90.4 to 68.1), and 5\,FPS lowered it by 34.9 and 66.7 points; we compare decreases because the native MOTA differs between the halves. A per-camera rate must satisfy the more demanding second half and would therefore stay at the native rate, forgoing the savings available in the first half. Such variation arises as vehicles stop and turn, crowds gather and disperse, and occlusions appear and clear.

\subsection{Requirements for Frame-Rate Control}
\label{sec:motivation-requirements}

Frame rate can therefore be set neither uniformly across cameras nor once per camera offline, which yields three requirements. First, the tracker must handle variable observation intervals, because lower rates weaken association and online control keeps changing the interval. Second, decisions must be made online from signals that reflect tracking difficulty rather than image change alone; Section~\ref{sec:eval-tradeoff} shows that Reducto, which filters frames by camera-side image differences, saves fewer detector calls than FlexTrack on crowded sequences and tracks less accurately on MOT17-13. Third, decisions must take effect at the source before encoding to reduce encoding, transmission, and inference together. Section~\ref{sec:methodology} addresses these requirements.

\section{Methodology}
\label{sec:methodology}

To meet the three requirements in Section~\ref{sec:motivation-requirements}, FlexTrack builds a frame-rate control loop for each stream. The sampling-aware tracker addresses the first requirement, the window-level temporal controller addresses the second, and source-side frame selection addresses the third.

\subsection{System Overview}
\label{sec:overview}

\begin{figure*}[t]
  \centering
  \includegraphics[width=0.9\textwidth]{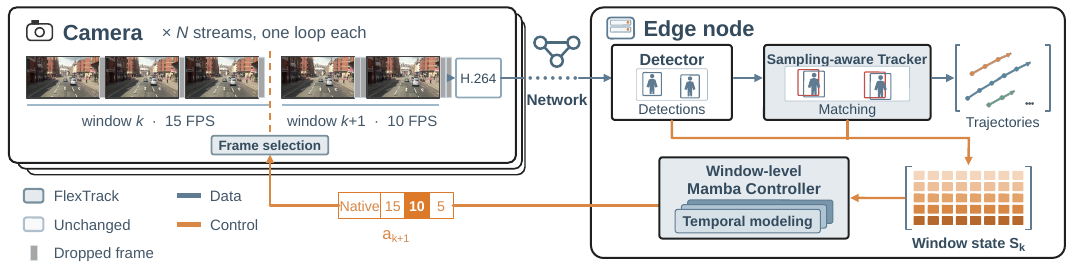}
  \caption{Per-stream closed-loop architecture of FlexTrack. On the data plane (blue arrows), the camera selects and H.264-encodes frames, while the edge node decodes them for detection and tracking. On the control plane (orange arrows), the Mamba controller encodes the pipeline's feature groups into window state $\mathbf{S}_k$ and returns the next-window frame rate $a_{k+1}$ to frame selection at the camera, so the new rate takes effect before encoding and streaming.}
  \Description{The closed-loop architecture of FlexTrack. A camera-side frame selection module chooses frames before H.264 encoding and streaming, an edge node runs detection and sampling-aware tracking, and a window-level controller sends the next-window action back to the camera side.}
  \label{fig:architecture}
\end{figure*}

Fig.~\ref{fig:architecture} shows the per-stream closed-loop architecture of FlexTrack. Frame selection runs at the camera, whereas the sampling-aware tracker and the window-level Mamba controller run on the edge node. FlexTrack is built on FairMOT~\cite{FairMOT} and keeps its learnable weights fixed. The camera only selects frames at the tier chosen by the controller and performs no content analysis. Each stream maintains its own controller instance, so frame-rate decisions are independent across streams.

On the data plane, the camera selects frames at the tier of the current window, and only the selected frames are H.264-encoded and transmitted to the edge node. The edge node decodes them and runs detection and sampling-aware tracking to produce target trajectories.

On the control plane, the controller reuses the detections, association outcomes, and track states that the edge-side pipeline already produces. It summarizes these outputs within a window into the window state $\mathbf{S}_k$, selects the next-window tier $a_{k+1}$ at the window boundary, and returns it to the camera. Decisions are enforced at the source because dropping frames at the edge saves only detection, whereas a frame skipped before encoding incurs no encoding, transmission, or inference cost.

Each stream operates on decision windows of $L=2.0$\,s. In window $k$, the camera samples at $a_k$ and the edge node constructs $\mathbf{S}_k$. At the end of the window, the controller maps $\mathbf{S}_k$ to $a_{k+1}$, and the source applies this action before encoding and transmission in window $k+1$. The action space is
\begin{equation}
a_{k+1} \in \mathcal{A} = \{f_{\text{nat}},\ 15,\ 10,\ 5\},
\end{equation}
where $f_{\text{nat}}$ is the native frame rate of the video and the other entries are target FPS tiers. We write $f_a$ for the target frame rate of action $a$. Because frames are sampled with integer strides, the realized rate may differ from $f_a$. Fixed tiers that exceed or equal $f_{\text{nat}}$ are excluded, and their output slots are masked during training and inference. The remaining subsections describe how the tracker handles changing observation intervals (Section~\ref{sec:tracker}), how the controller selects $a_{k+1}$ from $\mathbf{S}_k$ (Section~\ref{sec:controller}), and how it is trained without frame-rate labels (Section~\ref{sec:training}).

\subsection{Sampling-Aware Tracker}
\label{sec:tracker}

Tracking-by-detection methods usually assume one native frame between consecutive processed frames, and their motion prediction, velocity estimation, and lost-track retention are all designed for this fixed step. FlexTrack breaks this assumption because the observation interval changes with the tier. We denote the interval between two consecutive processed frames by $\Delta t$ in native-frame units, so $\Delta t=1$ at the native rate and $\Delta t=6$ when a 30\,FPS video is processed at 5\,FPS. The fixed-step assumption therefore fails in three places, and we adapt each of them below. The adaptations are applied identically in offline rollouts (Section~\ref{sec:training}) and online inference. They modify only the Kalman motion model and lost-track management, so they also apply to other Kalman-based tracking-by-detection methods, and Section~\ref{sec:eval-cross-tracker} applies them to ByteTrack.

\runinhead{Adaptive Kalman prediction and noise inflation (NI).} With a unit-step prediction, the Kalman filter extrapolates only one native frame of displacement, whereas the target has moved over $\Delta t$ native frames since the last observation. The predicted box therefore lags behind the target and becomes hard to associate. A fixed process noise also underestimates the uncertainty accumulated over the interval, so the filter places too much confidence in a prediction that has already drifted. We therefore extrapolate the state by the elapsed time. For the state $\mathbf{s}_t=[x,y,r,h,\dot{x},\dot{y},\dot{r},\dot{h}]^\top$, where $(x,y)$ is the box center, $r$ the aspect ratio, $h$ the height, and dots denote time derivatives, the transition matrix is
\begin{equation}
\mathbf{F}(\Delta t) =
\begin{bmatrix}
\mathbf{I}_4 & \Delta t \cdot \mathbf{I}_4 \\
\mathbf{0} & \mathbf{I}_4
\end{bmatrix},
\end{equation}
and the process-noise covariance grows with the interval,
\begin{equation}
\mathbf{Q}(\Delta t) = \eta(\Delta t)\mathbf{Q}(1), \quad
\eta(\Delta t) = 1 + \lambda_q(\Delta t - 1),
\end{equation}
with $\lambda_q = 0.15$.

\runinhead{Velocity decay (VD).} The extrapolated displacement is proportional to $\Delta t$. Under sparse observations, the velocity estimate comes from earlier observations, and when a target turns or stops, multiplying this stale velocity by a large $\Delta t$ pushes the prediction away from the target. We therefore decay the velocity before prediction, more strongly for longer intervals but no lower than $\gamma_{\min}$,
\begin{equation}
\tilde{\mathbf{v}}_{t-1} = \gamma(\Delta t)\mathbf{v}_{t-1}, \quad
\gamma(\Delta t) = \max\bigl(\gamma_{\min},\ \Delta t^{-p}\bigr),
\end{equation}
with $p = 0.25$ and $\gamma_{\min} = 0.5$.

\runinhead{Adaptive lifetime retention (LR).} When a target is occluded or missed, the tracker keeps it as a lost track and waits for re-association. The lost age accumulates in native frames, and the track is removed once its lost age exceeds the retention threshold. At lower frame rates, fewer observations arrive within the same duration, so a lost track receives fewer matching opportunities before removal. If the target reappears after its track has been removed, it receives a new identity. We therefore scale the base retention threshold $T_{\text{base}}$ with the current target frame rate $f_a$, so that lost tracks are retained longer at lower rates,
\begin{equation}
T_{\text{lost}}(f_a) =
T_{\text{base}} \cdot
\min\!\left(s_{\max},\ \left(\frac{f_{\text{nat}}}{f_a}\right)^\rho\right),
\end{equation}
with $\rho = 0.5$ and $s_{\max} = 2.5$.

\subsection{Window-Level Temporal Controller}
\label{sec:controller}

The controller uses the current tracking state to estimate how many frames the next window needs. Frame-rate demand is not a single-frame property. The detection count or association outcome of one frame may reflect only a transient fluctuation, whereas changes in demand appear in how detection density, association stability, track uncertainty, and runtime context evolve within a window. The controller therefore represents each processed frame in a window as a token and models the variable-length token sequence before selecting the next action. Rather than relying on hand-written rules, it learns the mapping from these sequences to frame-rate tiers from rollout-generated labels (Section~\ref{sec:training}).

Table~\ref{tab:feature-groups} lists the five feature groups. The Scene group pools the shared backbone outputs of FairMOT to capture scene and crowd context. The Detection group captures detection density and confidence. The Track group captures track uncertainty, lifetime, and appearance from up to $M=16$ tracked or lost tracks per frame, selected by decreasing confidence with lifetime breaking ties. The Association group captures matching stability. The Meta group records the current frame rate, $\Delta t$, the previous action, and progress within the window. A small MLP encodes each group, and the Track group encodes each track separately before concatenating mean- and max-pooled embeddings. The five group embeddings are fused into $\mathbf{x}_t\in\mathbb{R}^{256}$. How fast the state changes also indicates demand, but consecutive tokens are separated by different intervals under different tiers, so raw differences are not comparable across tiers. We therefore normalize the difference by the interval and concatenate it with $\mathbf{x}_t$ to form the token
\begin{equation}
\mathbf{u}_t=[\mathbf{x}_t;\ \Delta\mathbf{x}_t]\in\mathbb{R}^{512}, \quad
\Delta\mathbf{x}_t=\frac{\mathbf{x}_t-\mathbf{x}_{t-1}}{\Delta t_t},
\end{equation}
where $\Delta t_t$ is the interval preceding frame $t$, and $\Delta\mathbf{x}_t=\mathbf{0}$ for the first frame of each window. The number of tokens $T_k$ in window $k$ is set by $a_k$. For a 30\,FPS video and a 2\,s window, $T_k$ is 60 at the native rate and 10 at 5\,FPS. The token sequence $\mathbf{U}_k=\{\mathbf{u}_1,\ldots,\mathbf{u}_{T_k}\}$, the current action $a_k$, and the runtime context $\mathbf{f}_{\text{meta}}$ together form the controller-visible state $\mathbf{S}_k$.

\begin{table}[!htbp]
  \centering
  \caption{Controller feature groups.}
  \Description{The controller feature table lists scene, detection, track, association, and meta feature groups, their raw and encoded dimensions, and the runtime signal each group captures.}
  \label{tab:feature-groups}
  \footnotesize
  \setlength{\tabcolsep}{4pt}
  \renewcommand{\arraystretch}{1.12}
  \begin{tabular}{@{}L{0.22\columnwidth}C{0.21\columnwidth}L{0.47\columnwidth}@{}}
    \toprule
    Group & Raw $\to$ Enc. & Runtime signal \\
    \midrule
    Scene & $128{\to}64$ & scene and crowd context \\
    Detection & $24{\to}64$ & density and confidence \\
    Track & $16{\times}155{\to}64$ & uncertainty, lifetime, appearance \\
    Association & $20{\to}32$ & matching stability \\
    Meta & $11{\to}32$ & FPS, $\Delta t$, prev. action, progress \\
    \bottomrule
  \end{tabular}
\end{table}

Because the token count varies with the tier and multiple streams require concurrent inference, the aggregation model must handle variable-length sequences at low cost. We use Mamba~\cite{SSM/Mamba}, whose computation grows linearly with sequence length. The tokens are projected to 256 dimensions and processed by three residual Mamba blocks ($d_{\text{state}}=16$, $d_{\text{conv}}=4$, and $\text{expand}=2$). The output at the last valid token is mapped to logits over the four tiers by a linear head.

Jumping across several tiers between adjacent windows abruptly changes the observation interval and can break the continuity of motion prediction. Online inference therefore restricts the next action to the current tier and its adjacent tiers. Label selection and loss computation during training still use the full legal action set $\mathcal{A}$.

\subsection{Controller Training with Rollout-Generated Supervision}
\label{sec:training}

MOT datasets annotate object trajectories but not the frame rate each window should use. Moreover, the current frame-rate decision changes the tracker states in later windows, so training only on states produced at the native rate would not match deployment. FlexTrack generates frame-rate labels from trajectory annotations to address the first gap and builds training samples from states produced under different tiers to address the second. Because selecting a tier that is too low and one that is too high carry different risks, an asymmetric cost loss penalizes under-sampling more strongly.

\runinhead{Rollout-based label generation.} At each window boundary, we save a fully restorable snapshot $\mathbf{B}_k$ of the low-level tracker state, which differs from the controller-visible state $\mathbf{S}_k$. Starting from the same $\mathbf{B}_k$, we replay the next window under each legal action $a\in\mathcal{A}$, so all candidates start from an identical state and their results are directly comparable. Each replay reruns detection, association, and track updates with the adaptations in Section~\ref{sec:tracker} and evaluates MOTA and IDF1, in percent, against ground truth at the timestamps processed by that candidate. The composite score is $\text{Score}(a)=0.6\,\text{IDF1}(a)+0.4\,\text{MOTA}(a)$. To process as few frames as possible without a noticeable loss in tracking quality, the label is the lowest tier whose score is within $\varepsilon$ of the best legal candidate,
\begin{equation}
\begin{aligned}
a^\star
&= \arg\min_{a\in\mathcal{A}'_k} f_a,\\
\mathcal{A}'_k
&= \{a\in\mathcal{A} \mid
\text{Score}(a) \geq \max_{a'\in\mathcal{A}}\text{Score}(a') - \varepsilon\},
\end{aligned}
\end{equation}
with $\varepsilon=0.5$ percentage points.

\runinhead{Mixed-FPS state coverage.} Because the current decision affects later states, the controller must see states produced under different tiers. Starting from the snapshot $\mathbf{B}_{k-1}$ at the beginning of window $k$, we replay window $k$ under each legal action $a$ to obtain the controller state $\mathbf{S}_k^{(a)}$ and the boundary snapshot $\mathbf{B}_k^{(a)}$. Rollout labeling from $\mathbf{B}_k^{(a)}$ then yields the label $a_{k+1}^{\star(a)}$, and $(\mathbf{S}_k^{(a)},a_{k+1}^{\star(a)})$ forms a training pair. The meta features $\mathbf{f}_{\text{meta}}$ encode the current frame rate and the previous action.

\runinhead{Asymmetric cost loss.} Selecting a tier below the label can break tracking continuity, whereas selecting a higher tier mainly increases processing cost. Cross-entropy treats all incorrect tiers equally and cannot reflect this asymmetry, so we add an action-cost term,
\begin{equation}
\mathcal{L}=\lambda_{\text{ce}}\bigl(-\log p_y\bigr)+\lambda_{\text{cost}}\sum_{i\in\mathcal{A}}p_i c_i,
\end{equation}
with $\lambda_{\text{ce}}=\lambda_{\text{cost}}=1.0$, where $p_i$ is the masked softmax probability over the legal tiers and $y$ is the rollout label. The cost $c_i$ combines the normalized score regret relative to the best legal candidate with the deviation of tier $i$ from the label. For tiers below the label, both terms are weighted by 5. For tiers above the label, the score-regret weight remains 1.0, while the tier-deviation weight is reduced to 0.5. The label tier has zero cost, and costs are normalized by their maximum within each sample.

\section{Evaluation}
\label{sec:evaluation}

\subsection{Experiment Setup}
\label{sec:eval-setup}

\textbf{Datasets and split.} We evaluate FlexTrack on the second halves of the MOT16, MOT17-SDP, and MOT20 training sequences. For both FairMOT and ByteTrack, controllers are trained on the corresponding first halves, pooling MOT16 and MOT17 as MIX16\_17 and using a separate controller for MOT20. MOT17-SDP is the SDP image copy; no policy uses public detections.

\textbf{Baselines.} We compare FlexTrack with Native, Fixed-FPS, and reproduced Reducto~\cite{Reducto}. Native runs FairMOT at the native rate with the same frozen detector. Fixed-FPS uses FlexTrack's detector and sampling-aware tracker at constant targets of 15, 10, or 5\,FPS (Fixed15, Fixed10, and Fixed5) and is marked inapplicable when a target exceeds the native rate. Integer sampling strides make realized rates differ from targets on non-30\,FPS sequences, for example 12.5 and 8.3\,FPS for Fixed15 and Fixed10 at 25\,FPS. Reducto uses edge-feature differencing over 30-frame segments, shared calibration fitted on training halves, and the same detector checkpoints, input resolution, final detection threshold, and sampling-aware tracker as FlexTrack.

\textbf{Metrics.} Unless stated otherwise, MOTA and IDF1 are evaluated at each policy's processed timestamps. Detector-call savings are one minus the ratio of processed to raw frames. In deployment, we measure the H.264 payload at the edge receiver, the bidirectional IP traffic of the experimental TCP connections at the switch, and the board power from jtop's \texttt{Power TOT} readings sampled every 1\,s.

\textbf{Implementation.} The main benchmarks and deployment use the publicly released FairMOT weights, frozen and shared by all policies. Their training data include the full MOT17 and MOT20 training sequences, so absolute scores on the second halves are optimistic, and we interpret them as comparisons among policies that share this detector. For ByteTrack, YOLO26s detectors are trained on the same full training sequences, and the controllers are retrained with the same procedure and hyperparameters. Ground truth is used only for offline rollout labeling (Section~\ref{sec:training}) and evaluation, and online decisions use only intermediate tracking-pipeline outputs. The controller and tracker hyperparameters in Section~\ref{sec:methodology} are fixed across all benchmarks and the deployment.

\begin{table}[!t]
  \centering
  \caption{Per-sequence results on MOT17-SDP second-half.}
  \Description{The MOT17-SDP table groups subsequences and compares Native, fixed-rate, Reducto, and FlexTrack policies by MOTA, IDF1, and detector-call savings.}
  \label{tab:mot17}
  \scriptsize
  \setlength{\tabcolsep}{2.5pt}
  \begin{tabular}{@{}llrrr@{}}
    \toprule
    Sequence & Policy & MOTA (\%) & IDF1 (\%) & Saved calls (\%) \\
    \midrule
    MOT17-02 & Native (30\,FPS) & 62.3 & 65.7 & 0.00 \\
             & Fixed15 & 60.8 & 64.8 & 50.00 \\
             & Fixed10 & 60.2 & 66.0 & 66.67 \\
             & Fixed5 & 57.4 & 66.9 & 83.33 \\
             & Reducto & 61.3 & 65.3 & 33.67 \\
             & FlexTrack & 62.6 & 65.4 & 46.67 \\
    \midrule
    MOT17-04 & Native (30\,FPS) & 93.9 & 93.7 & 0.00 \\
             & Fixed15 & 93.9 & 94.7 & 49.90 \\
             & Fixed10 & 93.7 & 94.4 & 66.67 \\
             & Fixed5 & 93.4 & 93.2 & 83.24 \\
             & Reducto & 93.7 & 94.6 & 41.33 \\
             & FlexTrack & 93.8 & 92.3 & 57.14 \\
    \midrule
    MOT17-05 & Native (14\,FPS) & 80.0 & 83.8 & 0.00 \\
             & Fixed15 & -- & -- & -- \\
             & Fixed10 & 76.9 & 82.4 & 49.88 \\
             & Fixed5 & 75.9 & 78.2 & 66.59 \\
             & Reducto & 80.4 & 84.0 & 25.78 \\
             & FlexTrack & 81.6 & 85.3 & 20.05 \\
    \midrule
    MOT17-09 & Native (30\,FPS) & 74.5 & 71.6 & 0.00 \\
             & Fixed15 & 73.8 & 71.6 & 49.81 \\
             & Fixed10 & 73.1 & 70.2 & 66.54 \\
             & Fixed5 & 71.7 & 74.7 & 83.27 \\
             & Reducto & 73.6 & 68.9 & 15.97 \\
             & FlexTrack & 74.5 & 74.4 & 27.38 \\
    \midrule
    MOT17-10 & Native (30\,FPS) & 77.5 & 77.6 & 0.00 \\
             & Fixed15 & 74.7 & 70.7 & 49.85 \\
             & Fixed10 & 72.2 & 66.1 & 66.67 \\
             & Fixed5 & 58.7 & 54.9 & 83.18 \\
             & Reducto & 77.4 & 78.8 & 28.75 \\
             & FlexTrack & 77.7 & 81.1 & 22.63 \\
    \midrule
    MOT17-11 & Native (30\,FPS) & 86.6 & 87.8 & 0.00 \\
             & Fixed15 & 85.7 & 91.8 & 50.00 \\
             & Fixed10 & 85.3 & 89.6 & 66.67 \\
             & Fixed5 & 81.2 & 86.7 & 83.33 \\
             & Reducto & 87.1 & 91.3 & 15.11 \\
             & FlexTrack & 86.3 & 92.2 & 46.67 \\
    \midrule
    MOT17-13 & Native (25\,FPS) & 90.4 & 93.6 & 0.00 \\
             & Fixed15 & 68.1 & 76.2 & 49.87 \\
             & Fixed10 & 46.2 & 52.6 & 66.67 \\
             & Fixed5 & 23.7 & 35.0 & 80.00 \\
             & Reducto & 88.9 & 92.7 & 20.53 \\
             & FlexTrack & 90.6 & 93.4 & 17.87 \\
    \bottomrule
  \end{tabular}
\end{table}

\subsection{Adaptive Frame-Rate Control and Resource Savings}
\label{sec:eval-tradeoff}

We examine whether FlexTrack allocates frames according to tracking demand, both across sequences and over time within a sequence. Tables~\ref{tab:mot17} and~\ref{tab:mot20} report per-sequence FairMOT results on the second halves of MOT17-SDP and MOT20. On MOT16, which annotates the same videos with older labels, FlexTrack yields the same detector-call savings as on MOT17-SDP (Table~\ref{tab:matched-quality}).

\textbf{Overall results.} On all 11 sequences, FlexTrack saves 17.87\%--57.14\% of detector calls, with MOTA between 1.3 percentage points below and 1.6 points above that of Native. No single fixed tier achieves this on every sequence. Fixed15 costs little MOTA on most sequences but lowers it from 90.4 to 68.1 on MOT17-13, where Fixed5 lowers it to 23.7. A fixed rate would therefore have to be calibrated for each sequence, whereas FlexTrack uses one controller per dataset.

\begin{table}[t]
  \centering
  \caption{Per-sequence results on MOT20 second-half.}
  \Description{The MOT20 table groups subsequences and compares Native, fixed-rate, Reducto, and FlexTrack policies by MOTA, IDF1, and detector-call savings.}
  \label{tab:mot20}
  \scriptsize
  \setlength{\tabcolsep}{2.5pt}
  \begin{tabular}{@{}llrrr@{}}
    \toprule
    Sequence & Policy & MOTA (\%) & IDF1 (\%) & Saved calls (\%) \\
    \midrule
    MOT20-01 & Native (25\,FPS) & 67.7 & 74.1 & 0.00 \\
             & Fixed15 & 67.6 & 76.2 & 49.77 \\
             & Fixed10 & 66.8 & 75.8 & 66.51 \\
             & Fixed5 & 65.2 & 73.1 & 80.00 \\
             & Reducto & 67.3 & 74.5 & 32.09 \\
             & FlexTrack & 67.7 & 76.5 & 47.44 \\
    \midrule
    MOT20-02 & Native (25\,FPS) & 68.2 & 64.1 & 0.00 \\
             & Fixed15 & 67.9 & 66.3 & 49.96 \\
             & Fixed10 & 67.5 & 68.6 & 66.64 \\
             & Fixed5 & 66.3 & 67.6 & 79.94 \\
             & Reducto & 68.0 & 64.3 & 34.80 \\
             & FlexTrack & 68.3 & 66.5 & 52.34 \\
    \midrule
    MOT20-03 & Native (25\,FPS) & 81.2 & 86.3 & 0.00 \\
             & Fixed15 & 79.9 & 85.6 & 49.96 \\
             & Fixed10 & 79.4 & 84.7 & 66.67 \\
             & Fixed5 & 78.3 & 84.1 & 79.97 \\
             & Reducto & 81.1 & 86.5 & 29.01 \\
             & FlexTrack & 79.9 & 85.2 & 47.96 \\
    \midrule
    MOT20-05 & Native (25\,FPS) & 77.9 & 82.5 & 0.00 \\
             & Fixed15 & 77.3 & 82.8 & 50.00 \\
             & Fixed10 & 77.0 & 82.8 & 66.65 \\
             & Fixed5 & 76.1 & 81.4 & 79.98 \\
             & Reducto & 77.8 & 82.6 & 27.68 \\
             & FlexTrack & 77.4 & 82.7 & 48.49 \\
    \bottomrule
  \end{tabular}
\end{table}

\begin{figure}[!t]
  \centering
  \includegraphics[width=\linewidth]{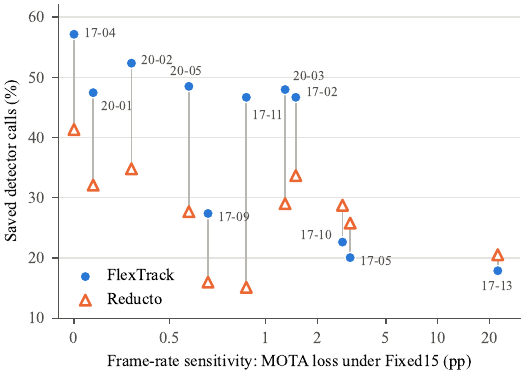}
  \caption{Frame-rate sensitivity and detector-call savings per sequence. Sensitivity is the MOTA loss of Fixed15 relative to Native (Fixed10 for the 14\,FPS MOT17-05); the horizontal axis is logarithmic above 1 point. Gray lines connect FlexTrack and Reducto on the same sequence. FlexTrack saves the least on the three most sensitive sequences and more on the other eight; Reducto's savings show no such grouping.}
  \Description{A scatter plot with frame-rate sensitivity on the horizontal axis and saved detector calls on the vertical axis for 11 MOT17 and MOT20 sequences. FlexTrack points lie between 46.67 and 57.14 percent for seven low-sensitivity sequences, at 27.38 percent for MOT17-09, and between 17.87 and 22.63 percent for the three most sensitive sequences, MOT17-05, MOT17-10, and MOT17-13. Reducto points lie between 15.11 and 41.33 percent without a corresponding split.}
  \label{fig:eval-sensitivity}
\end{figure}

\textbf{Allocation by tracking demand.} Fig.~\ref{fig:eval-sensitivity} relates the frame-rate sensitivity of each sequence, measured as its MOTA loss under Fixed15 (or Fixed10 for the 14\,FPS MOT17-05), to detector-call savings. The sequences fall into two groups. On the three sensitive sequences, MOT17-05, MOT17-10, and MOT17-13, FlexTrack saves only 17.87\%--22.63\% of detector calls; on the other eight, it saves 27.38\%--57.14\%, and at least 46.67\% on seven of them. This split does not simply follow camera motion. Like the three sensitive sequences, MOT17-11 is recorded by a moving camera, yet it loses only 0.9 points under Fixed15, and FlexTrack saves 46.67\% on it.

\textbf{Adaptation within a sequence.} On the 25\,FPS MOT17-13, any single reduced tier would save about 50\% or more of detector calls but lower MOTA by at least 22.3 points, so a per-camera calibration would keep the native rate and save nothing. FlexTrack saves 17.87\% without losing MOTA (90.6 vs.\ 90.4 for Native), which is possible only if it lowers the rate in some windows and keeps the native rate in others. MOT17-05 and MOT17-10 show the same behavior.

\textbf{Comparison with Reducto.} Reducto filters frames by camera-side image differences. Both methods pass the selected frames to the same sampling-aware tracker, so they differ only in frame selection. Their accuracy is similar, with a largest MOTA decrease of 1.5 percentage points for Reducto and 1.3 points for FlexTrack, but they allocate frames differently (Fig.~\ref{fig:eval-sensitivity}). Reducto saves more than FlexTrack only on the three sensitive sequences, where it has lower MOTA and IDF1, and it saves the least on the low-sensitivity MOT17-09 and MOT17-11. On the other eight sequences, FlexTrack saves 11.41--31.56 percentage points more, and any accuracy advantage of Reducto there is at most 2.3 points. Camera motion and dense crowds cause large image differences, which likely keep Reducto sampling densely even where tracking tolerates lower rates. This pattern is consistent with the observation in Section~\ref{sec:introduction} that frame-rate demand is reflected in tracking states rather than in image change.

\FloatBarrier

\subsection{Validity of Processed-Timestamp Evaluation}
\label{sec:observation-coverage}

Section~\ref{sec:eval-tradeoff} scores each policy at its own processed timestamps, which leaves two questions open. FlexTrack and Native are scored on different frames, and a target that appears only in skipped frames is never scored.

\textbf{Matched-frame evaluation.} We rescore the full-rate outputs of Native at the timestamps processed by FlexTrack, denoted Native-Matched (Table~\ref{tab:matched-quality}). At these timestamps, both policies obtain identical detections from the same frozen detector, allowing us to compare their tracking quality on identical evaluation frames. Across the three datasets, FlexTrack saves 35.61\%--49.50\% of detector calls, its MOTA is at most 0.47 percentage points below that of Native-Matched, and its IDF1 does not decrease.

\begin{table}[t]
  \centering
  \caption{Tracking quality at matched timestamps and detector-call savings. MOTA and IDF1 (\%) are recomputed from pooled counts within each dataset. FP and FN denote false positives and false negatives.}
  \Description{Native-Matched and FlexTrack are compared on identical evaluation frames using MOTA, IDF1, false positives, false negatives, and detector-call savings.}
  \label{tab:matched-quality}
  \scriptsize
  \setlength{\tabcolsep}{2pt}
  \renewcommand{\arraystretch}{1.1}
  \begin{tabular}{@{}llrrrrr@{}}
    \toprule
    Dataset & Policy & MOTA $\uparrow$ & IDF1 $\uparrow$ & FP $\downarrow$ & FN $\downarrow$ & \shortstack{Saved calls\\(\%) $\uparrow$} \\
    \midrule
    MOT16 & Native-Matched & 81.41 & 83.58 & 1,081 & 4,246 & 0.00 \\
          & FlexTrack & 81.38 & 84.12 & 1,043 & 4,304 & 35.61 \\
    \midrule
    MOT17-SDP & Native-Matched & 82.57 & 83.94 & 753 & 4,292 & 0.00 \\
              & FlexTrack & 82.57 & 84.61 & 713 & 4,348 & 35.61 \\
    \midrule
    MOT20 & Native-Matched & 77.04 & 80.82 & 7,784 & 75,047 & 0.00 \\
          & FlexTrack & 76.57 & 80.94 & 8,075 & 76,536 & 49.50 \\
    \bottomrule
  \end{tabular}
\end{table}

\textbf{Trajectory coverage.} A target that is never sampled is invisible to processed-timestamp evaluation. Following Kazhamiaka et al.~\cite{Kazhamiaka2021AVQuery}, we measure the fraction of valid ground-truth trajectories with at least one annotated frame processed. FlexTrack covers all trajectories on MOT16 and MOT17-SDP and 1,416 of the 1,418 on MOT20, and each of the two missed trajectories has only one valid annotated frame. The fixed tiers, in contrast, miss 1.47\%--2.36\% of the trajectories on MOT17-SDP.

These two checks indicate that the savings in Section~\ref{sec:eval-tradeoff} come neither from scoring different frames nor from missing entire targets.

\subsection{Cross-Tracker Evaluation}
\label{sec:eval-cross-tracker}

To test whether FlexTrack depends on FairMOT, we apply it to ByteTrack~\cite{ByteTrack}, which combines a separate detector with motion-only association, the prevailing tracking-by-detection design. The Scene group uses the P5 feature map of the YOLO26s neck, and the 128-dimensional appearance features in the Track group are set to zero because ByteTrack has no re-identification branch. MOT16 shares its videos with MOT17, so we report results on MOT17-SDP and MOT20.

\begin{table}[!htbp]
  \centering
  \caption{Cross-tracker results with ByteTrack. The last column gives the largest per-sequence MOTA decrease relative to Native.}
  \Description{The cross-tracker table compares Native, Native-Matched, Fixed15, and FlexTrack with ByteTrack on MOT17-SDP and MOT20 by MOTA, IDF1, detector-call savings, and the largest per-sequence MOTA decrease. Fixed15 loses up to 29.07 points of MOTA on a single sequence, whereas FlexTrack loses at most 2.86 points.}
  \label{tab:cross-tracker}
  \footnotesize
  \setlength{\tabcolsep}{2.7pt}
  \begin{tabular}{@{}llrrrr@{}}
    \toprule
    Dataset & Method & MOTA $\uparrow$ & IDF1 $\uparrow$ & \shortstack{Saved\\calls (\%) $\uparrow$} & \shortstack{Max MOTA\\drop $\downarrow$} \\
    \midrule
    MOT17-SDP & Native & 62.46 & 66.49 & 0.00 & -- \\
              & Native-Matched & 63.53 & 66.73 & 0.00 & -- \\
              & Fixed15 & 61.06 & 66.41 & 42.05 & 29.07 \\
              & FlexTrack & 64.12 & 67.08 & 19.59 & 2.86 \\
    \midrule
    MOT20 & Native & 74.52 & 73.20 & 0.00 & -- \\
          & Native-Matched & 75.85 & 76.49 & 0.00 & -- \\
          & Fixed15 & 73.20 & 72.85 & 49.97 & 3.79 \\
          & FlexTrack & 75.66 & 76.27 & 39.80 & 1.45 \\
    \bottomrule
  \end{tabular}
  \par\smallskip
  \begin{minipage}{\columnwidth}
    \footnotesize
    Native-Matched denotes full-rate Native outputs evaluated at FlexTrack's processed timestamps.
  \end{minipage}
\end{table}

\textbf{Overall results.} FlexTrack saves 19.59\% of detector calls on MOT17-SDP and 39.80\% on MOT20 (Table~\ref{tab:cross-tracker}), with MOTA 0.59 percentage points above and 0.19 points below that of Native-Matched, respectively.

\textbf{Allocation by tracking demand.} As with FairMOT, reduced frame rates hurt MOT17-05, MOT17-10, and MOT17-13 the most. FlexTrack keeps the native rate on all three, whereas Fixed15 lowers MOTA on MOT17-13 by 29.07 points. On MOT20, it likewise saves the least on MOT20-03 (8.31\%), where Fixed15 costs the most MOTA. Per sequence, the largest MOTA decrease is 2.86 points for FlexTrack and 29.07 points for Fixed15 (Table~\ref{tab:cross-tracker}). These results indicate that tracking-state-driven control transfers to a tracker that separates detection from association and uses no appearance features.

\begin{figure*}[!t]
  \centering
  \includegraphics[width=0.90\textwidth]{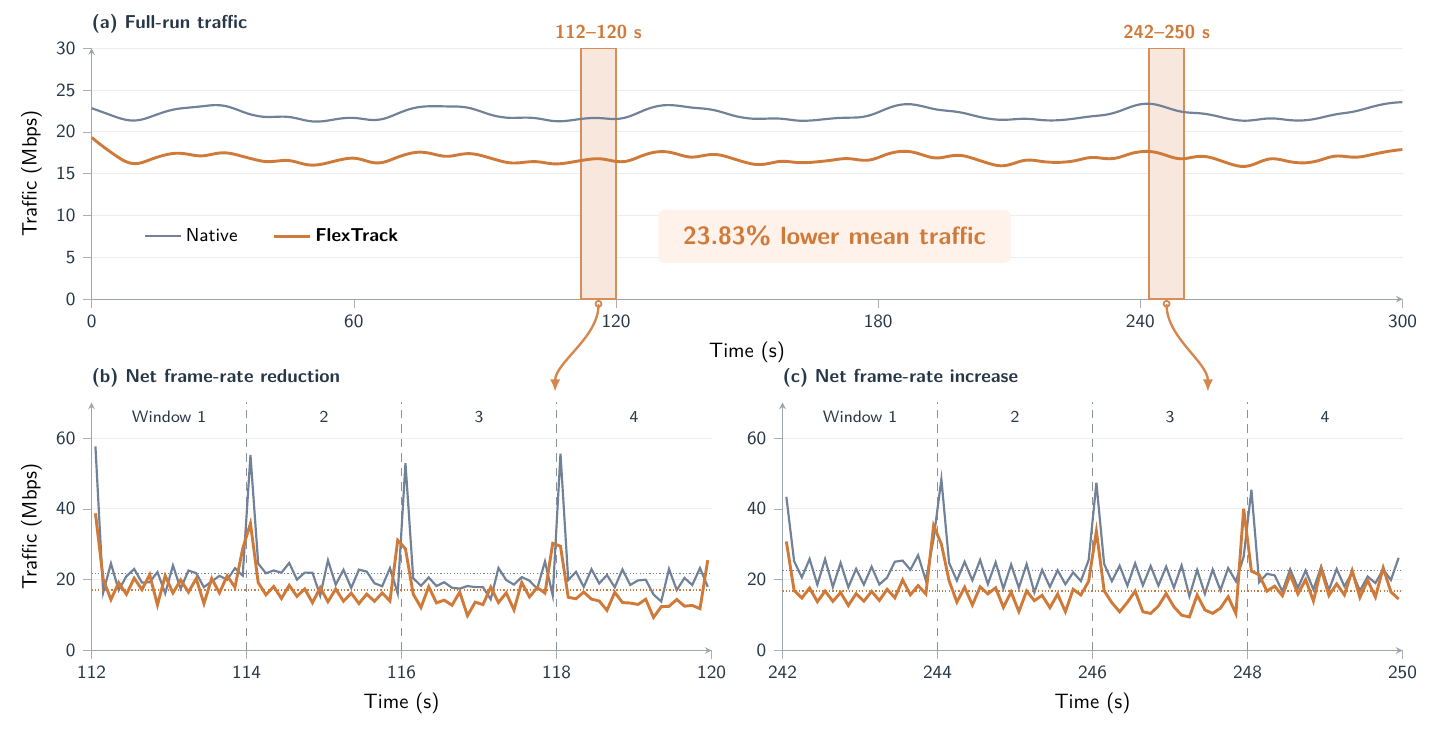}
  \caption{Four-stream IP traffic during 300\,s of replay using complete 2\,s windows, excluding the final sub-2\,s window of each clip. FlexTrack reduces mean traffic by 23.83\% relative to Native (24.87\% with partial windows included, Table~\ref{tab:deployment}). The overview uses 20\,s Hann smoothing. The lower panels show 100\,ms averages over four consecutive 2\,s decision windows in each interval.}
  \Description{A four-stream IP traffic overview compares Native in blue-gray with FlexTrack in orange over 300 seconds and highlights 112 to 120 seconds and 242 to 250 seconds. Curved arrows connect these intervals to two detail plots, each spanning four consecutive 2-second decision windows (Windows 1 to 4) for net frame-rate reduction (left) and net frame-rate increase (right). Over complete 2-second windows, mean traffic is 22.10 Mbps for Native and 16.83 Mbps for FlexTrack.}
  \label{fig:deployment-bandwidth}
\end{figure*}

\subsection{Edge Deployment}
\label{sec:eval-deployment}

The benchmarks above count only detector calls. Here we test, in a real multi-stream system, whether source-side frame selection reduces transmission, whether the control loop takes effect promptly, and whether accuracy holds after encoding, decoding, and network transfer.

\textbf{Deployment setup.} Four Linux hosts stream pre-recorded MOT sequences over RTSP through a gigabit switch to a Jetson AGX Xavier in 15\,W mode with locked clocks. The hosts encode with FFmpeg H.264 at a constant quantization parameter of 23 with an IDR frame every 2\,s, and the edge decodes the streams with NVDEC and runs TensorRT-backed FlexTrack at 1088$\times$608. At each window boundary, the edge returns each host's next-window frame rate via RTSP \texttt{SET\_PARAMETER} over the same link, and the host selects frames before encoding. The hosts loop the second-half clips of MOT17-09, MOT17-13, MOT20-01, and MOT20-02 for five minutes, so the workload contains one sensitive sequence (MOT17-13) and three low-sensitivity ones. Native streams at the native rate without feedback. MOTA and IDF1 are computed after aligning predictions with clip timestamps in each replay cycle.

\begin{table}[!t]
  \centering
  \begin{minipage}{\columnwidth}
  \centering
  \caption{Four-stream results of FlexTrack relative to Native.}
  \Description{Per-stream and aggregate H.264 payload reductions, Saved Frames, MOTA and IDF1 changes, board power, and average bidirectional IP traffic rate.}
  \label{tab:deployment}
  \footnotesize
  \renewcommand{\arraystretch}{1.08}
  \setlength{\tabcolsep}{2pt}
  \begin{tabular*}{\columnwidth}{@{}L{\dimexpr.22\columnwidth-\tabcolsep\relax}C{\dimexpr.265\columnwidth-2\tabcolsep\relax}C{\dimexpr.185\columnwidth-2\tabcolsep\relax}C{\dimexpr.165\columnwidth-2\tabcolsep\relax}C{\dimexpr.165\columnwidth-\tabcolsep\relax}@{}}
    \toprule
    Stream & \shortstack{H.264 payload $\downarrow$\\(\%)} & \shortstack{Saved\\Frames (\%)} & \shortstack{$\Delta$MOTA\\(pp)} & \shortstack{$\Delta$IDF1\\(pp)} \\
    \midrule
    MOT17-09 & 18.94 & 27.20 & $-0.23$ & $+2.17$ \\
    MOT17-13 & 11.47 & 17.87 & $-0.04$ & $-0.28$ \\
    MOT20-01 & 32.93 & 46.01 & $-0.06$ & $+1.29$ \\
    MOT20-02 & 35.40 & 51.95 & $+0.10$ & $+2.82$ \\
    \midrule
    All streams & 24.89 & 35.35 & $-0.06$ & $+1.50$ \\
    \midrule
    \multicolumn{5}{@{}p{\columnwidth}@{}}{Board power (W) \hfill Native 10.73 $\rightarrow$ FlexTrack 9.72 ($-9.37\%$)} \\
    \multicolumn{5}{@{}p{\columnwidth}@{}}{IP traffic (Mbps) \hfill Native 22.17 $\rightarrow$ FlexTrack 16.66 ($-24.87\%$)} \\
    \bottomrule
  \end{tabular*}
  \par\smallskip
  \begin{minipage}{\columnwidth}
    \scriptsize
    Savings are relative to Native, and accuracy changes are FlexTrack minus Native in percentage points (pp). The All streams row pools bytes and frames and averages the accuracy changes.
  \end{minipage}
  \end{minipage}
\end{table}

\textbf{Transmission.} FlexTrack processes 35.35\% fewer frames than Native and reduces the H.264 payload by 24.89\% and the IP traffic by 24.87\% (Table~\ref{tab:deployment}). The payload falls less than the frame count because the fixed 2\,s IDR interval leaves the number of I frames per second unchanged, so selection removes mainly the smaller P frames, and P frames spanning longer intervals tend to carry larger residuals. Board power falls by 9.37\%, less than the frame count, because it includes system consumption beyond detector inference.

\textbf{Loop response.} Traffic drops in the window after the controller lowers the tiers and rises after it raises them (Fig.~\ref{fig:deployment-bandwidth}), so the edge decisions take effect at the sources within one window.

\textbf{Accuracy and per-stream adaptation.} On every stream, MOTA stays within 0.23 percentage points of that of Native, and the average IDF1 does not decrease. The per-stream savings, from 17.87\% on MOT17-13 to 51.95\% on MOT20-02, are within 1.5 points of the benchmark savings on the same sequences in Section~\ref{sec:eval-tradeoff}, so after encoding and network transfer the controller decides much as it does on the offline benchmarks.

\subsection{Ablation Studies}
\label{sec:eval-ablation}

We ablate the tracker components (Section~\ref{sec:tracker}) and the state features and adjacent-tier constraint (Section~\ref{sec:controller}) on the second half of MOT17-SDP, adding MOT20 for the adjacent-tier constraint.

\begin{table}[!htbp]
  \centering
  \caption{Tracker ablation on MOT17-SDP second-half. The first row is the base with $\mathbf{F}(\Delta t)$ only.}
  \Description{The tracker ablation table compares combinations of lifetime retention, noise inflation, and velocity decay by MOTA, IDF1, and detector-call savings.}
  \label{tab:tracker-ablation}
  \small
  \begin{tabular}{@{}cccrrr@{}}
    \toprule
    LR & NI & VD & MOTA & IDF1 & Saved calls (\%) \\
    \midrule
    & & & 82.20 & 84.29 & 34.71 \\
    $\surd$ & & & 82.55 & 84.50 & \textbf{35.61} \\
    & $\surd$ & & 82.52 & 84.30 & \textbf{35.61} \\
    & & $\surd$ & 82.35 & 84.37 & 35.24 \\
    $\surd$ & $\surd$ & $\surd$ & \textbf{82.57} & \textbf{84.61} & \textbf{35.61} \\
    \bottomrule
  \end{tabular}
\end{table}

\textbf{Sampling-aware tracker components.} Table~\ref{tab:tracker-ablation} starts from a base with the time-aware transition $\mathbf{F}(\Delta t)$ and adds LR, NI, and VD individually and together. Each component alone raises MOTA, and all three together give the highest MOTA and IDF1, 0.37 and 0.32 percentage points above the base, with 0.90 points more savings. The gains are modest, likely because FlexTrack introduces longer observation intervals mainly when tracking is relatively easy, limiting the additional benefit of these adaptations.

\begin{table}[!htbp]
  \centering
  \caption{Feature group ablation on MOT17-SDP second-half.}
  \Description{The feature ablation table compares the full controller token against variants that remove scene, detection, tracking, association, or meta features, reporting MOTA, IDF1, and detector-call savings.}
  \label{tab:feature-ablation}
  \small
  \setlength{\tabcolsep}{3pt}
  \begin{tabular}{@{}llrrr@{}}
    \toprule
    Variant & Removed & MOTA & IDF1 & Saved calls (\%) \\
    \midrule
    Full Token & -- & \textbf{82.57} & \textbf{84.61} & 35.61 \\
    w/o Scene & Scene & 81.54 & 84.10 & 35.20 \\
    w/o Detection & Detection & 81.64 & 84.10 & 34.67 \\
    w/o Track & Track & 81.84 & 84.07 & 35.50 \\
    w/o Assoc. & Association & 81.56 & 83.82 & \textbf{41.93} \\
    w/o Meta & Meta & 80.68 & 83.68 & 38.89 \\
    \bottomrule
  \end{tabular}
\end{table}

\textbf{Window state features.} We remove one feature group at a time and retrain the controller (Table~\ref{tab:feature-ablation}). Removing any group lowers MOTA by 0.73--1.89 percentage points and IDF1 by 0.51--0.93 points, so the groups are complementary. Removing the Association or Meta group raises the savings to 41.93\% or 38.89\% but costs 1.01 or 1.89 points of MOTA, trading accuracy for savings rather than reaching a better operating point.

\textbf{Adjacent-tier constraint.} Compared with unrestricted inference, restricting each window to the current or an adjacent tier (Section~\ref{sec:controller}) raises MOTA from 81.40 to 82.57 and IDF1 from 83.73 to 84.61 on MOT17-SDP. On MOT20, MOTA and IDF1 change by less than 0.05 points, likely because static cameras and slowly moving crowds make tier jumps cheap.

\FloatBarrier

\section{Related Work}
\label{sec:related-work}

\subsection{Efficient Multi-Object Tracking}
\label{sec:rw-mot}

Multi-object tracking (MOT) commonly follows tracking-by-detection, linking frame-level detections into trajectories. Existing methods improve motion prediction, appearance features, and association strategies, or adopt joint detection-and-tracking architectures~\cite{SORT,DeepSORT,StrongSORT,ByteTrack,FairMOT,MOTRv2}. Recent work further addresses low-light or crowded scenes~\cite{STRACK,HAMOT,TraceNet} and lightweight occlusion-aware association~\cite{LightTrack-ReID}. These methods generally assume fixed-rate inputs and optimize tracking after frames are available.

Work on down-sampled MOT is closest to FlexTrack. SR-Track~\cite{SR-Track} shows that aggressive down-sampling breaks the linear-motion assumption of conventional Kalman filtering and therefore requires dedicated sparse-observation handling. FlexTrack shares this concern, but addresses a different control problem. SR-Track improves tracking for a given sparse sequence, whereas FlexTrack selects the next-window frame rate online and pushes that decision to the video source. The distinction is that existing efficient MOT methods mainly answer how to track given frames, while FlexTrack treats frame rate itself as an edge-system control variable.

\subsection{Runtime Adaptation in Edge Video Analytics}
\label{sec:rw-eva}

Edge video analytics systems adapt runtime configurations to video content and resource conditions through profiling, prediction, and scheduling~\cite{EdgeVASurvey,AWStream,EdgeAdaptor,Distream}. VideoStorm~\cite{VideoStorm} balances accuracy, resource cost, and delay tolerance; Chameleon~\cite{chameleon} selects camera-specific configurations as content changes; and SmartAdapt~\cite{SmartAdapt} predicts which detection branch to use for mobile video. Other work adapts camera-side encoding quality to inference sensitivity~\cite{AccMPEG} or uses online feedback to jointly adjust frame quality and bandwidth~\cite{EdgeAdaptiveInfoGathering}.

Multi-stream edge deployments add another layer of resource contention. Systems such as Gecko~\cite{Gecko} and JCAB~\cite{JCAB} include cross-stream configuration or bandwidth allocation under shared edge resources, highlighting resource contention across shared links and accelerators under dynamic multi-stream workloads. DeepScale~\cite{DeepScale} and FastTuner~\cite{FastTuner} are the closest edge MOT adaptation systems. DeepScale adjusts input frame size for smart-camera and edge-server MOT, while FastTuner jointly tunes resolution and backbone model and reduces online profiling cost. Their control target is still how each admitted frame is processed. FastTuner explicitly treats frame rate as an orthogonal dimension outside its action space~\cite{FastTuner}. FlexTrack focuses on that complementary dimension by selecting the next-window source-side sampling rate.

\subsection{Frame Selection and Temporal Sampling}
\label{sec:rw-frame-selection}

Temporal redundancy has motivated resource-efficient video analytics. DeepCache~\cite{DeepCache} reuses intermediate results across video frames, Reducto~\cite{Reducto} filters camera-side frames based on content and query accuracy, DDS~\cite{DDS} uses server feedback to guide video transmission, and CRUCIO~\cite{CRUCIO} coordinates keyframe filtering and neural compression for object detection. NoScope~\cite{NoScope} skips frames with difference detectors and specialized models, Glimpse~\cite{Glimpse} sends only trigger frames to a server and tracks objects on the device in between, MARLIN~\cite{MARLIN} invokes DNN detection only when it detects significant changes, Detect-or-Track~\cite{DetectOrTrack} learns when to run a detector instead of a tracker, and FrameBoost~\cite{FrameBoost} triggers detection using estimated tracking error. These methods decide frame by frame from content change, tracking reliability, or tracking error, whereas FlexTrack selects a window-level source frame rate from edge-side tracking state. Adaptive sampling has also been combined with detection-based edge tracking~\cite{AdaptiveSamplingTracking}, while Gecko~\cite{Gecko} and JCAB~\cite{JCAB} incorporate sampling intervals or bandwidth allocation into multi-stream control.

Frame selection has also been studied in video understanding, where models choose a subset of frames for question answering, reasoning, or keyframe-based analysis~\cite{Flexible,Q-Frame,adaptivekeyframesampling}. This line shares the observation that video contains substantial temporal redundancy. The MOT setting adds a different constraint. A frame-rate decision changes the temporal gap used by motion prediction, the number of observations available before a track expires, and the ambiguity of cross-frame association. FlexTrack couples temporal sampling with tracker adaptation, tracker-produced runtime state, and source-side feedback before encoding and transmission. Each action jointly affects source load, source-to-edge traffic, detector calls, and MOT association conditions.

\section{Conclusion}
\label{sec:conclusion}

This paper presented FlexTrack, which treats source-side frame rate as a per-stream online resource-control variable driven by tracking states. Its sampling-aware tracker accommodates variable observation intervals, while a window-level temporal controller selects sampling density from tracking-pipeline outputs. The source applies these decisions before encoding, linking resource control with identity maintenance through an independent closed loop for each stream.

On public benchmarks, FlexTrack saves 17.9--57.1\% of detector calls with MOTA close to Native on every sequence. It saves the least where reduced frame rates hurt tracking most and adapts the rate within a sequence, whereas no fixed rate is safe on all sequences. Matched-frame evaluation and trajectory coverage confirm that these savings do not stem from the evaluation protocol. With ByteTrack, FlexTrack shows the same allocation pattern. In a four-stream edge deployment, it reduces processed frames by 35.35\% and network traffic by 24.87\%, with average MOTA within 0.1 percentage points of Native. Tracking-state feedback can thus guide source-side sampling to reduce detector calls and network traffic while maintaining tracking accuracy.

\bibliographystyle{IEEEtran}
\bibliography{reference}

\end{document}